\pdfoutput=1
\documentclass[journal]{IEEEtran}
\usepackage{cite}
\usepackage{amsmath,amssymb,amsfonts}
\usepackage{graphicx}
\usepackage{hyperref}
\hypersetup{hidelinks=true}
\usepackage{textcomp}
\usepackage{booktabs}
\makeatletter
\newcommand{\needspaceIEEE}[1]{\@IEEEtranneedspace{#1}{\vfill}}
\makeatother

\begin{document}

\title{TNT: A Channel-Agnostic Transformer for Joint Sleep Staging and Arousal Detection from Any PSG Montage}

\author{Haoyang Zeng$^{*}$, Qichen Li$^{*}$, Kimia Ramezan, Shenghan Wen, Nona Rajabi, Robert J. Thomas, M. Brandon Westover, and Samaneh Nasiri
\thanks{This work has been submitted to the IEEE for possible publication. Copyright may be transferred without notice, after which this version may no longer be accessible.}
\thanks{$^{*}$H. Zeng and Q. Li contributed equally to this work.}
\thanks{H. Zeng, Q. Li, K. Ramezan, S. Wen, and S. Nasiri are with the Department of Biomedical Informatics, Emory School of Medicine, Atlanta, GA, USA (e-mail: hzeng48@emory.edu; qichen.li@emory.edu; kimia.ramezan@emory.edu; swen30@emory.edu; snasiri@emory.edu). Corresponding author: Samaneh Nasiri.}
\thanks{N. Rajabi is with the Department of Electrical Engineering, KTH Royal Institute of Technology, Stockholm, Sweden (e-mail: nonar@kth.se).}
\thanks{R. J. Thomas is  with Beth Israel Deaconess Medical Center, Harvard Medical School, Boston, MA, USA (e-mail: rthomas1@bidmc.harvard.edu)}
\thanks{M. B. Westover is  with Neurology and Neurological Sciences, Stanford University, Stanford, CA, (e-mail: mbwest@stanford.edu).}}

\maketitle

\begin{abstract}
Sleep disruption is an early marker of neurological disease. Automated polysomnography scoring could make sleep assessment scalable, but most existing models have three limitations: they need a fixed sensor montage, score sleep stages and events in separate or sequential pipelines, and stage sleep only in coarse 30-second epochs. We present the Tri-level Neural Transformer (TNT), a channel-agnostic, multimodal, multitask model that scores sleep at high temporal resolution. From raw EEG, EOG, and chin EMG, TNT outputs a sleep stage and arousal probability every second, 30 times finer than standard epoch-based scoring. TNT combines a learnable Gabor filterbank tokenizer, a sequence-level transformer modeling four minutes of context within each channel, and a mask-aware channel-level transformer fusing whichever channels are present. Each channel is identified by its electrode positions and modality rather than an input slot, and random channel dropping during training keeps one model competitive with single-EEG inputs. Trained on 43,440 nights and tested on 14,544 held-out nights across five Human Sleep Project cohorts, TNT reached a sleep-staging macro-F1 of 0.790 and an arousal event F1 of 0.431 with all channels, and retained a macro-F1 of 0.757 and event F1 of 0.365 with a single central EEG derivation. Across every evaluated channel configuration, TNT achieved the highest sleep-staging macro-F1 and arousal event F1 against five sleep-staging models and three fine-tuned EEG foundation models, whose performance dropped sharply when channels were removed. TNT provides one model for sleep staging and arousal detection across full and reduced montages without retraining.
\end{abstract}


\needspaceIEEE{5\baselineskip}
\section{Introduction}
\IEEEPARstart{S}{leep} is essential for cognitive, metabolic, and neurological health~\cite{luyster2012sleep}. Disrupted sleep architecture is among the earliest measurable signs of neurodegenerative diseases such as Alzheimer's and Parkinson's disease~\cite{comella2007sleep, peter2015sleep}, and sleep problems affect 50--80\% of children with autism spectrum disorder or ADHD~\cite{konofal2010sleep, bruni2025sleep}. Yet systematic sleep monitoring remains difficult to scale.

Clinical sleep assessment relies on polysomnography (PSG), a multimodal recording of electroencephalography (EEG), electrooculography (EOG), electromyography (EMG), and cardiorespiratory signals, whose joint interpretation underpins sleep staging, arousal detection, breathing-event classification, and limb-movement detection~\cite{berry2017aasm, rundo2019polysomnography}. These tasks are physiologically coupled: arousals often follow apneas and fragment sleep architecture, and limb movements co-occur with cortical arousals~\cite{nasiri2025caisr, thapa2026multimodal}. Manual scoring takes roughly two hours per recording and suffers from substantial inter- and intra-rater variability~\cite{nasiri2025caisr, nasiri2023exploiting, ganglberger2024refining}.

Deep learning has advanced automated sleep analysis~\cite{loh2020automated, yao2025foundation}, yet three limitations persist. First, most models are montage-dependent: trained on a fixed sensor configuration, they degrade when channels are missing or differ across sites, a pervasive barrier when moving from the sleep laboratory to ambulatory or home devices~\cite{birrer2024evaluating, doner2025luna}. Second, systems are single-task~\cite{phan2022sleeptransformer} or sequentially coupled, so that staging errors propagate to event detection~\cite{nasiri2025caisr}. Third, nearly all staging systems inherit the 30-second AASM epoch, a convention rooted in paper-based scoring rather than physiology, although mixed-stage transitions within an epoch are well documented~\cite{schulz2008rethinking, stephansen2018neural}. Sub-epoch outputs are feasible~\cite{perslev2021usleep, follin2025optimizing} and have been linked to sleep instability and clinical outcomes~\cite{stephansen2018neural, sun2026health}, but they have not been combined with channel-agnostic multimodal fusion and joint event detection.

We introduce the Tri-level Neural Transformer (TNT), which addresses these limitations in a single model trained and evaluated on 72,482 nights from 59,071 subjects in five clinical cohorts of the Human Sleep Project (HSP)~\cite{li2026humansleep}. Our contributions are as follows.
\begin{enumerate}
\item \emph{A channel-agnostic hierarchical multimodal model.} TNT encodes PSG at three levels: a learnable Gabor filterbank turns every second of each channel into a spectral token, a sequence-level transformer models four minutes of context within each channel, and a mask-aware channel-level transformer fuses the available channels. Each channel is identified by its electrode positions and modality instead of an input slot, so one network accepts any number and combination of EEG, EOG, and chin EMG channels.
\item \emph{Joint per-second scoring.} TNT predicts a sleep stage and an arousal probability every second in a single forward pass, resolving arousals (3--15\,s) at their native time scale; aggregated to 30-s epochs, its staging is at least as accurate as that of epoch-level models.
\item \emph{Robustness across montages.} On held-out nights under 12 channel configurations, one TNT model degrades gracefully from the full montage (macro-F1 0.790, arousal event F1 0.431) to a single EEG derivation (0.757 and 0.365). It achieves the highest staging macro-F1 and arousal event F1 among five sleep-staging models and three fine-tuned EEG foundation models in every configuration in which they were evaluated, with the largest margins on sparse montages.
\end{enumerate}
\section{Related Work}
\label{sec:related}
\subsubsection{Deep Learning for Sleep Staging}
Automated staging has progressed from CNN--RNN models on 30-s epochs, such as DeepSleepNet~\cite{supratak2017deepsleepnet}, SeqSleepNet~\cite{phan2019seqsleepnet}, and XSleepNet~\cite{phan2021xsleepnet}, to attention-based models such as AttnSleep~\cite{eldele2021attnsleep}, SleepTransformer~\cite{phan2022sleeptransformer}, and U-Sleep~\cite{perslev2021usleep}. Their front ends either compute spectrograms (SeqSleepNet, SleepTransformer) or learn unconstrained convolution kernels (DeepSleepNet, AttnSleep, U-Sleep). In speech processing, learnable front ends instead constrain the first layer to parameterized band-pass filters, so that the frequency decomposition is learned while every filter remains interpretable~\cite{ravanelli2018speaker, zeghidour2021leaf}; such front ends have rarely been explored for PSG.

\subsubsection{Foundation Models}
BIOT~\cite{yang2023biot}, LaBraM~\cite{jianglarge}, and CBraMod~\cite{wangcbramod} pretrain on large EEG corpora with masked-token objectives. LaBraM identifies channels by name in a fixed electrode vocabulary, BIOT by input slot, and CBraMod by order in a convolutional positional encoding, and all are fine-tuned for one montage at a time. SleepFM~\cite{thapa2026multimodal} learns contrastive PSG representations that accommodate several montages, but its separately fine-tuned heads have been evaluated for sleep staging, apnea severity, and disease prediction, not for arousal or other event detection.

\subsubsection{Channel-Agnostic and Multitask Scoring}
U-Sleep~\cite{perslev2021usleep} trains on random EEG--EOG derivation pairs but requires exactly one of each. FlexSleepTransformer~\cite{guo2024flexsleeptransformer} attends over a flexible channel set, contrastive imagination imputes missing modalities~\cite{shen2024robust}, AnySleep~\cite{grieger2025anysleep} stages sleep from any EEG or EOG channels at adjustable resolution, and LUNA~\cite{doner2025luna} encodes scalp-EEG channels by their electrode coordinates. These models address staging alone or scalp EEG without EOG and EMG. Conversely, systems that cover several scoring tasks, including CAISR~\cite{nasiri2025caisr}, run them as a sequential pipeline with a fixed channel set per task~\cite{nasiri2025caisr, tripathi2025automated}, so staging errors propagate to event detection and arousal cues cannot inform ambiguous stage transitions. To our knowledge, no model combines channel-agnostic input across PSG modalities with joint staging and event detection.

\section{Methods}
\begin{figure*}[!t]
    \centering
    \includegraphics[width=\textwidth]{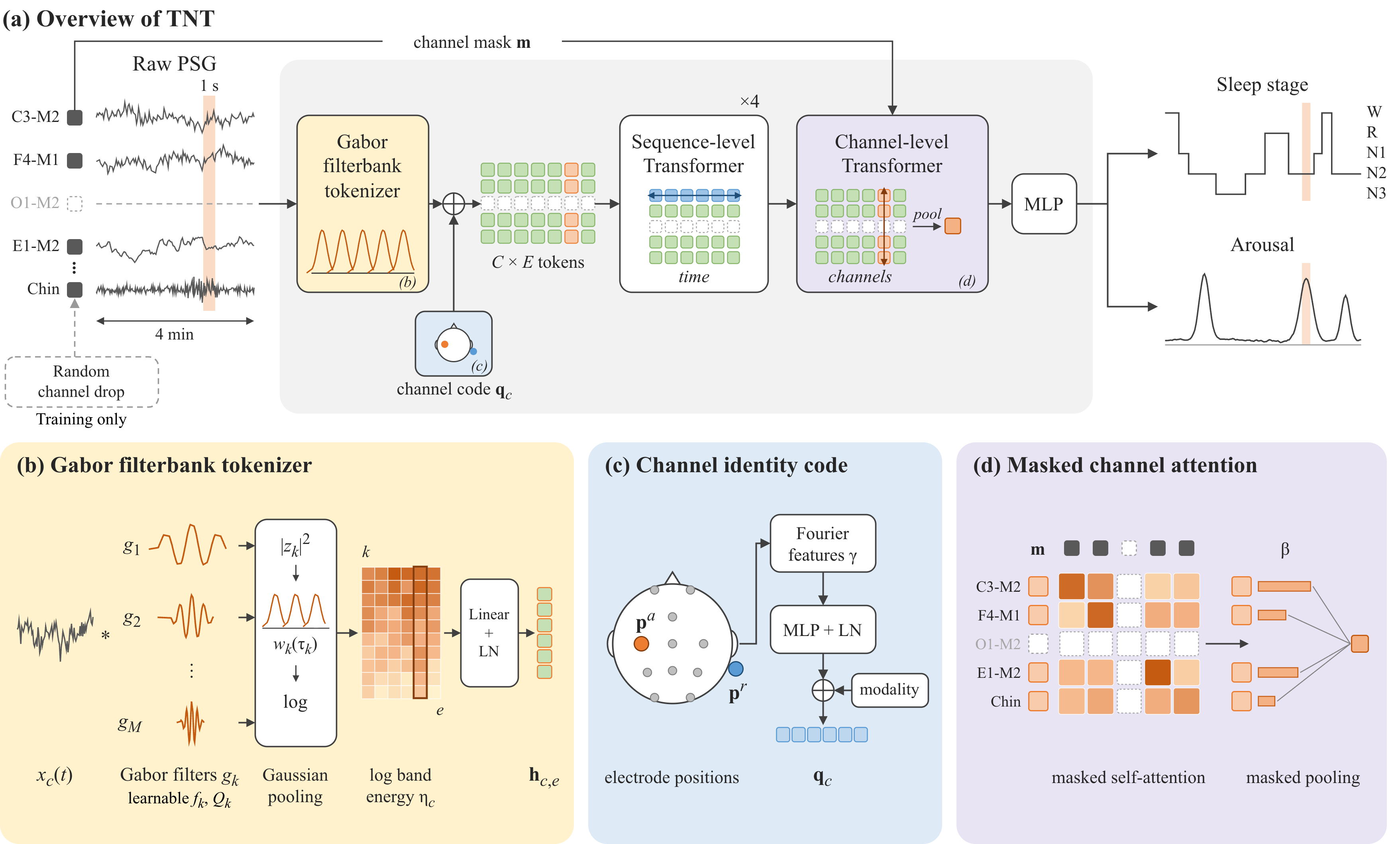}
    \caption{\textbf{Overview of the TNT architecture.} (a) Each channel of a 4-min PSG window is converted into one token per second and tagged with a channel identity code. A sequence-level transformer models time within each channel, a channel-level transformer fuses the available channels, and an MLP outputs a sleep stage and an arousal probability every second. Missing channels in the dashed line are masked. During training, channels are also dropped at random. (b) Gabor filterbank tokenizer. (c) Channel identity code from electrode positions and modality. (d) Masked channel attention and pooling.}
    \label{fig:tnt_architecture}
\end{figure*}

TNT is a hierarchical sequence-to-sequence transformer that predicts a sleep stage and an arousal label for every second of raw PSG (Fig.~\ref{fig:tnt_architecture}).

\subsection{Problem Formulation}
Each night provides a variable set of EEG, EOG, and chin EMG channels with per-second stage labels $y^{(s)}\in\mathcal{Y}_s=\{\mathrm{N3},\mathrm{N2},\mathrm{N1},\mathrm{REM},\mathrm{W}\}$ and arousal labels $y^{(a)}\in\mathcal{Y}_a=\{\mathrm{no\ event},\mathrm{arousal}\}$. Recordings are segmented into windows of $E$ frames of 1\,s, each containing $L=100$ samples at 100\,Hz, giving an input $\mathbf{X}\in\mathbb{R}^{C\times E\times L}$ with a binary mask $\mathbf{m}\in\{0,1\}^{C}$ marking the available channels. TNT learns $f_{\theta}:(\mathbf{X},\mathbf{m})\mapsto(\mathcal{Y}_s\times\mathcal{Y}_a)^{E}$.

\subsection{TNT Architecture}

TNT consists of a Gabor filterbank tokenizer, a channel identity encoding, a sequence-level and a channel-level transformer encoder, and multitask heads. All components share weights across channels, so the same network processes any number and combination of channels. We describe the computations for one window.

\subsubsection{Gabor filterbank tokenizer}
Sleep staging and arousal scoring rely on the power of canonical EEG rhythms, namely delta (0.5--4Hz), theta (4--8Hz), alpha (8--13Hz), sigma (11--16Hz), and beta (16--30Hz), and on how it changes within a few seconds~\cite{berry2017aasm}. Rather than computing fixed spectral features or learning unconstrained convolution kernels, TNT tokenizes each channel with a bank of $M$ learnable complex Gabor filters~\cite{gabor1946theory} applied directly to the raw signal, in the spirit of learnable front ends for raw audio~\cite{ravanelli2018speaker, zeghidour2021leaf}. Let $x_c(t)$ denote the raw signal of channel $c$ over the window. Filter $k\in\{1,\dots,M\}$ is a complex sinusoid at center frequency $f_k$ under a Gaussian envelope,
\begin{equation}
g_k(t)=\frac{2}{\sqrt{2\pi}\,\sigma_k}\exp\!\left(-\frac{t^2}{2\sigma_k^2}\right)\exp\!\left(i2\pi f_k t\right),
\end{equation}
with temporal width $\sigma_k=Q_k/(2\pi f_k)$, so that its frequency response is a Gaussian centered at $f_k$ with standard deviation $f_k/Q_k$ and unit gain at $f_k$. The filter output $z_{c,k}=x_c*g_k$ is the analytic signal of band $k$, and $|z_{c,k}(t)|^2$ is its instantaneous energy. The band energies are pooled around the center $t_e=e-0.5$\,s of every frame $e\in\{1,\dots,E\}$ with a learnable Gaussian window and compressed logarithmically:
\begin{equation}
\eta_{c,e,k}=\log\Big(\textstyle\sum_{t} w_k(t-t_e)\,|z_{c,k}(t)|^2+\epsilon\Big),
\end{equation}
where $w_k$ is a unit-sum Gaussian kernel with standard deviation $\tau_k$ and $\epsilon$ is a small constant for numerical stability. The filterbank is therefore parameterized only by three physically interpretable quantities per filter, $(f_k,Q_k,\tau_k)$, which are learned jointly with the rest of the network. We use $M=64$ filters with center frequencies initialized log-spaced between 0.3 and 45\,Hz, $Q_k=6$, and $\tau_k=0.5$\,s, so that the filterbank initially covers the Delta to Beta range with constant relative resolution. Long kernels at low frequencies resolve slow waves, whereas short kernels at high frequencies follow spindles and fast arousal-related activity. The convolutions are computed exactly in the frequency domain over the window.

The per-modality standardized log band energies $\widetilde{\boldsymbol{\eta}}_{c,e}$ are projected to the embedding dimension $D$:
\begin{equation}
\mathbf{h}_{c,e}=W_2\,\mathrm{LN}\!\left(W_1\widetilde{\boldsymbol{\eta}}_{c,e}+\mathbf{b}_1\right)+\mathbf{b}_2\in\mathbb{R}^{D},
\end{equation}
where $\mathrm{LN}$ denotes layer normalization. The same filterbank and projection are shared by all channels and modalities, yielding one token per second for every channel.

\subsubsection{Channel identity encoding}
Because recordings contain different channels, a channel cannot be identified by its index in the input tensor. Inspired by coordinate-based channel encodings in topology-agnostic EEG models~\cite{doner2025luna}, TNT describes each channel by the electrodes it is recorded from. Let $\mathbf{p}^{\mathrm{a}}_c,\mathbf{p}^{\mathrm{r}}_c\in\mathbb{R}^{3}$ denote the positions of the active and reference electrodes of channel $c$, normalized by the head radius and taken from the standard 10-05 system~\cite{oostenveld2001five}. Each position is mapped to random Fourier features~\cite{tancik2020fourier},
\begin{equation}
\gamma(\mathbf{p})=\left[\mathbf{p},\ \sin(2\pi\mathbf{B}^\top\mathbf{p}),\ \cos(2\pi\mathbf{B}^\top\mathbf{p})\right],
\end{equation}
where $\mathbf{B}\in\mathbb{R}^{3\times 32}$ is a fixed random matrix with entries drawn from $\mathcal{N}(0,0.5^2)$, so that nearby electrodes receive similar codes and an electrode unseen during training is placed between its neighbors. The channel identity code is
\begin{equation}
\mathbf{q}_c=\mathrm{LN}\!\left(\mathrm{MLP}\!\left([\gamma(\mathbf{p}^{\mathrm{a}}_c);\gamma(\mathbf{p}^{\mathrm{r}}_c)]\right)\right)+\mathbf{e}_{\mathrm{mod}(c)}\in\mathbb{R}^{D},
\end{equation}
where $\mathbf{e}_{\mathrm{mod}(c)}$ is a learnable modality embedding. 
For sensors without a scalp position, such as the chin EMG, learnable vectors replace the Fourier features and a learnable embedding of the channel name is added. During training, electrode positions are perturbed with Gaussian noise. The identity code is added to every token of the channel, and missing channels are zeroed:
\begin{equation}
\mathbf{t}_{c,e}=m_c\left(\mathbf{h}_{c,e}+\mathbf{q}_c\right).
\end{equation}

\subsubsection{Sequence-level transformer encoder}
Before any information is exchanged across channels, the length-$E$ token sequence $\mathbf{Z}_c=[\mathbf{t}_{c,1},\dots,\mathbf{t}_{c,E}]^\top\in\mathbb{R}^{E\times D}$ of every available channel is contextualized by a stack of four transformer blocks~\cite{vaswani2017attention} shared across channels,
\begin{equation}
\mathbf{S}_{c} = \mathrm{SEQ}(\mathbf{Z}_{c}) \in \mathbb{R}^{E\times D}.
\end{equation}
Temporal order is encoded with rotary position embeddings~\cite{su2024roformer}, which rotate the query and key of frame $i$ by a position-dependent matrix $\mathbf{R}_i$ so that attention scores depend only on the time offset between frames, $(\mathbf{R}_i q_i)^\top \mathbf{R}_j k_j=q_i^\top\mathbf{R}_{j-i}k_j$. Modeling time before fusion gives each channel its own temporal context, so its representation still reflects the surrounding minutes of signal when the other channels are missing.

\subsubsection{Channel-level transformer encoder}
To fuse the channels and weigh their contributions at each frame, we use a channel-level transformer encoder. Given the sequence-level representations for frame $e$, we have a length-$C$ channel token sequence
\[
\mathbf{Z}^{\mathrm{chn}}_{e}
=
\left[
\mathbf{S}_{1,e},\dots,\mathbf{S}_{C,e}
\right]^\top
\in \mathbb{R}^{C \times D}.
\]
We then apply a transformer block to model cross-channel dependencies:
\begin{equation}
\mathbf{H}^{\mathrm{chn}}_{e} = \mathrm{CHN}(\mathbf{Z}^{\mathrm{chn}}_{e};\mathbf{m}) \in \mathbb{R}^{C\times D}.
\end{equation}
During self-attention, the binary channel mask $\mathbf{m}$ is applied to keys and values, so that available channels attend only to available channel tokens. More specifically, for each attention head the attention weight between channels $i,j\in\{1,\dots,C\}$ is computed as
\begin{equation}
a_{i,j}
=
\frac{\exp\!\left(q_i^\top k_j / \sqrt{d_k}\right)\, m_j}
{\sum_{\ell=1}^{C}\exp\!\left(q_i^\top k_\ell / \sqrt{d_k}\right)\, m_\ell},
\end{equation}
where $q_i$ and $k_j$ denote the query and key vectors of the channel tokens; the output of channel $i$ is $\sum_j a_{i,j} v_j$, with $v_j$ the value vectors.

To obtain one representation per frame, we aggregate the channel tokens with a mask-aware attention-based aggregation layer. The attention score for channel $i$ is
\begin{equation}
s^{\mathrm{chn}}_{e,i} = \mathbf{u}^\top \tanh\!\left(\mathbf{W} \mathbf{H}^{\mathrm{chn}}_{e,i} + \mathbf{b}\right),
\end{equation}
where $\mathbf{W}$, $\mathbf{b}$, and $\mathbf{u}$ are learnable parameters. The normalized weights and aggregated representation are then
\begin{equation}
\begin{gathered}
\beta_{e,i}
=
\frac{m_i\exp(s^{\mathrm{chn}}_{e,i})}
{\sum_{j=1}^{C} m_j\exp(s^{\mathrm{chn}}_{e,j})},
\\
\mathbf{h}^{\mathrm{chn}}_{e}
=
\sum_{i=1}^{C}\beta_{e,i}\,\mathbf{H}^{\mathrm{chn}}_{e,i}
\in \mathbb{R}^{D}.
\end{gathered}
\end{equation}
In this way, missing channels are excluded from both self-attention and aggregation, while available channels are fused.

\subsubsection{Multitask classification heads}
A shared multilayer perceptron followed by a linear head for each task $t\in\{s,a\}$ maps the frame representation to logits $\boldsymbol{\ell}^{(t)}_{e}=W_t\,\mathrm{MLP}(\mathbf{h}^{\mathrm{chn}}_{e})+\mathbf{b}_t\in\mathbb{R}^{K_t}$ with probabilities $p^{(t)}_{e,k}=\mathrm{softmax}(\boldsymbol{\ell}^{(t)}_{e})_k$. To handle class imbalance, each task uses a weighted focal loss~\cite{lin2017focal},
\begin{equation}
\mathcal{L}^{(t)}=\frac{1}{E}\sum_{e=1}^{E} w^{(t)}_{y_e}\,\bigl(1-p^{(t)}_{e,y_e}\bigr)^{\gamma}\,\mathrm{CE}\bigl(\boldsymbol{\ell}^{(t)}_{e}, y^{(t)}_{e}\bigr),
\end{equation}
where $w^{(t)}_{y_e}$ is the weight of the target class $y_e=y^{(t)}_e$ and $\gamma$ the focusing parameter, and the objective is $\mathcal{L}=\sum_{t}\lambda_t\,\mathcal{L}^{(t)}$. All parameters, including the filter parameters $(f_k,Q_k,\tau_k)$, are optimized end to end with AdamW~\cite{loshchilov2019decoupled}.

\section{Experiments}
\subsection{Datasets}
\label{sec:datasets}
TNT was trained and evaluated on the Human Sleep Project (HSP)~\cite{li2026humansleep}, a large collection of clinical PSG recordings across five cohorts. Following a subject-level partition, 43,440 nights were used for training, 14,498 nights for validation, and 14,544 nights for testing. The recordings do not share a common montage, where each night contributes all of its EEG, EOG, and chin EMG channels, between 3 and 24 per night. All recordings were scored according to AASM into five sleep stages at 30-second resolution, with arousal events annotated by start and end times. Selection criteria, channel derivations, labels, and preprocessing are detailed in Supplementary Section~S1, and cohort characteristics in Supplementary Table~S1.

\subsection{Experimental setup}
\subsubsection{Training}
TNT is trained on 4-minute windows ($E=240$) drawn at random positions of the training nights. To let one model serve any sensor configuration, every window is presented with a random subset of its channels, where channels are randomly dropped while one EEG derivation is always kept, and removed channels are masked exactly like missing ones ($m_c=0$). We train the model with five random seeds and report the mean and standard deviation over seeds. The training details and hyperparameters are given in Supplementary Section~S2.

\subsubsection{Baselines}
We compare TNT with five sleep-staging models, DeepSleepNet~\cite{supratak2017deepsleepnet}, SleepTransformer~\cite{phan2022sleeptransformer}, AttnSleep~\cite{eldele2021attnsleep}, U-Sleep~\cite{perslev2021usleep}, and SeqSleepNet~\cite{phan2019seqsleepnet}, each retrained on the montage of its original publication (C3-M2; C3-M2 and E1-M2 for U-Sleep; C3-M2, E1-M2, and chin EMG for SeqSleepNet), and with three EEG foundation models, LaBraM~\cite{jianglarge}, CBraMod~\cite{wangcbramod}, and BIOT~\cite{yang2023biot}, fine-tuned separately for each task on six EEG derivations. To match TNT’s 4-minute context, each EEG foundation model is followed by a one-layer sequence-level transformer encoder to generate predictions. All baselines use the same nights, preprocessing, and seeds as TNT. We did not include CAISR~\cite{nasiri2025caisr} as a baseline because each of its models requires a predefined channel set: its sleep-staging model uses two EEG derivations, one EOG, chin EMG, thoracic and abdominal respiratory effort, and ECG, and its arousal model uses EEG, EOG, chin EMG, and ECG~\cite{nasiri2025caisr}. It therefore cannot be run on the reduced EEG/EOG/EMG configurations studied here, and on full montages it relies on cardiorespiratory signals that TNT does not receive, which would not be a matched-input comparison. Details are given in Supplementary Section~S3.

\subsubsection{Evaluation}
All models are evaluated on whole test nights. Sleep staging is assessed with macro-F1, Cohen's $\kappa$, and balanced accuracy, and arousal detection with the sample-level macro-F1, the event-level F1, and AUPRC. TNT is tested under 12 channel configurations obtained by removing channels at inference, from all channels of a night down to a single EEG derivation. Because the baselines score 30-second epochs, sleep-staging comparisons with them average TNT's per-second probabilities within each epoch, whereas arousal detection is compared at 1-second resolution. Because stage labels are scored at 30-s resolution and broadcast to every second, per-second staging metrics measure agreement with the epoch labels rather than with true second-level stage boundaries. Details are given in Supplementary Section~S4.

\subsection{Results}
\begin{table*}[!t]
\centering
\caption{Sleep staging and arousal detection results on the test nights under four channel configurations. Sleep staging is scored on 30-s epochs and arousal detection on 1-s frames, mean{\scriptsize$\pm$sd} over five training seeds.}
\label{tab:main}
\setlength{\tabcolsep}{4pt}
\begin{tabular}{llcccccc}
\toprule
& & \multicolumn{3}{c}{Sleep staging (30 s)} & \multicolumn{3}{c}{Arousal detection (1 s)} \\
\cmidrule(lr){3-5} \cmidrule(l){6-8}
Channels & Model & F1 & $\kappa$ & Bal.\ Acc. & F1 & Event F1 & AUPRC \\
\midrule
All channels & \textbf{TNT (ours)} & 0.796{\scriptsize$\pm$0.001} & 0.769{\scriptsize$\pm$0.001} & 0.804{\scriptsize$\pm$0.003} & 0.563{\scriptsize$\pm$0.008} & 0.431{\scriptsize$\pm$0.013} & 0.390{\scriptsize$\pm$0.001} \\
\midrule
5 channels$^{\mathrm{a}}$ & \textbf{TNT (ours)} & 0.788{\scriptsize$\pm$0.001} & 0.758{\scriptsize$\pm$0.001} & 0.797{\scriptsize$\pm$0.003} & 0.545{\scriptsize$\pm$0.007} & 0.397{\scriptsize$\pm$0.012} & 0.366{\scriptsize$\pm$0.001} \\
\midrule
6 EEG$^{\mathrm{b}}$ & LaBraM & 0.767{\scriptsize$\pm$0.016} & \textbf{0.749}{\scriptsize$\pm$0.017} & 0.765{\scriptsize$\pm$0.013} & \textbf{0.633}{\scriptsize$\pm$0.020} & 0.381{\scriptsize$\pm$0.066} & \textbf{0.366}{\scriptsize$\pm$0.016} \\
 & CBraMod & 0.711{\scriptsize$\pm$0.016} & 0.689{\scriptsize$\pm$0.015} & 0.708{\scriptsize$\pm$0.021} & 0.629{\scriptsize$\pm$0.015} & 0.353{\scriptsize$\pm$0.028} & 0.329{\scriptsize$\pm$0.019} \\
 & BIOT & 0.738{\scriptsize$\pm$0.007} & 0.718{\scriptsize$\pm$0.007} & 0.735{\scriptsize$\pm$0.007} & 0.595{\scriptsize$\pm$0.016} & 0.256{\scriptsize$\pm$0.039} & 0.309{\scriptsize$\pm$0.012} \\
 & \textbf{TNT (ours)} & \textbf{0.777}{\scriptsize$\pm$0.001} & 0.747{\scriptsize$\pm$0.002} & \textbf{0.782}{\scriptsize$\pm$0.003} & 0.539{\scriptsize$\pm$0.006} & \textbf{0.394}{\scriptsize$\pm$0.010} & 0.323{\scriptsize$\pm$0.002} \\
\midrule
C3-M2 & DeepSleepNet & 0.754{\scriptsize$\pm$0.005} & 0.728{\scriptsize$\pm$0.008} & 0.751{\scriptsize$\pm$0.006} & -- & -- & -- \\
 & SleepTransformer & 0.735{\scriptsize$\pm$0.001} & 0.715{\scriptsize$\pm$0.002} & 0.733{\scriptsize$\pm$0.005} & -- & -- & -- \\
 & AttnSleep & 0.681{\scriptsize$\pm$0.002} & 0.638{\scriptsize$\pm$0.002} & 0.682{\scriptsize$\pm$0.003} & -- & -- & -- \\
 & U-Sleep$^{\mathrm{c}}$ & 0.739{\scriptsize$\pm$0.009} & 0.711{\scriptsize$\pm$0.011} & 0.734{\scriptsize$\pm$0.006} & -- & -- & -- \\
 & SeqSleepNet$^{\mathrm{c}}$ & 0.548{\scriptsize$\pm$0.013} & 0.493{\scriptsize$\pm$0.021} & 0.536{\scriptsize$\pm$0.021} & -- & -- & -- \\
 & LaBraM & 0.377{\scriptsize$\pm$0.084} & 0.360{\scriptsize$\pm$0.082} & 0.417{\scriptsize$\pm$0.060} & 0.506{\scriptsize$\pm$0.019} & 0.047{\scriptsize$\pm$0.074} & 0.147{\scriptsize$\pm$0.030} \\
 & CBraMod & 0.504{\scriptsize$\pm$0.018} & 0.474{\scriptsize$\pm$0.017} & 0.519{\scriptsize$\pm$0.018} & \textbf{0.608}{\scriptsize$\pm$0.021} & 0.316{\scriptsize$\pm$0.045} & 0.261{\scriptsize$\pm$0.021} \\
 & BIOT & 0.585{\scriptsize$\pm$0.037} & 0.526{\scriptsize$\pm$0.035} & 0.588{\scriptsize$\pm$0.033} & 0.601{\scriptsize$\pm$0.014} & 0.293{\scriptsize$\pm$0.031} & 0.271{\scriptsize$\pm$0.013} \\
 & \textbf{TNT (ours)} & \textbf{0.763}{\scriptsize$\pm$0.001} & \textbf{0.729}{\scriptsize$\pm$0.002} & \textbf{0.768}{\scriptsize$\pm$0.003} & 0.534{\scriptsize$\pm$0.007} & \textbf{0.365}{\scriptsize$\pm$0.011} & \textbf{0.301}{\scriptsize$\pm$0.001} \\
\bottomrule
\end{tabular}
\\[2pt]\footnotesize{$^{\mathrm{a}}$C3-M2, C4-M1, E1-M2, E2-M1, chin EMG. $^{\mathrm{b}}$F3-M2, F4-M1, C3-M2, C4-M1, O1-M2, O2-M1. $^{\mathrm{c}}$Trained with EOG (U-Sleep) or EOG and chin EMG (SeqSleepNet); the missing inputs are set to zero.}
\end{table*}

\begin{figure*}[!t]
    \centering
    \includegraphics[width=\textwidth]{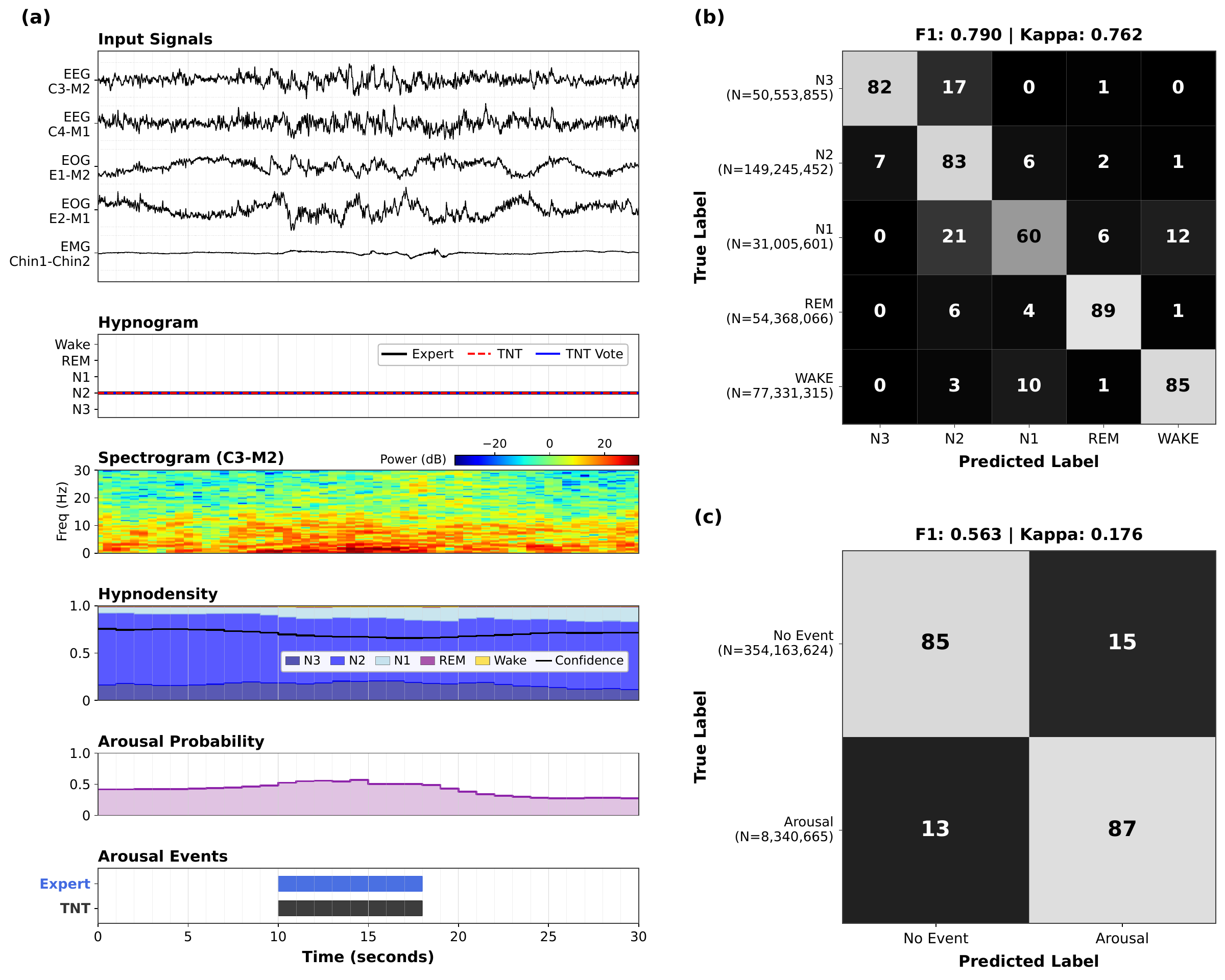}
    \caption{\textbf{TNT with all channels of a night.}
    (a) A representative 30-second segment of a test night with all channels input, with the outputs of TNT: hypnogram, C3--M2 spectrogram, hypnodensity, arousal probability, and expert/TNT annotations. (b) Sleep-staging confusion matrix, showing strong discrimination for N3, N2, REM, and Wake, with remaining confusion concentrated in N1. (c) Arousal detection confusion matrix at a threshold of 0.5 (row-normalized, \%).}
    \label{fig:tnt_sleep_arousal}
\end{figure*}

\begin{table*}[!t]
\centering
\caption{TNT on all 12 channel configurations of the test set at its native 1-s resolution (one model; mean{\scriptsize$\pm$sd} over five seeds).}
\label{tab:configs}
\begin{tabular}{lcccccc}
\toprule
& \multicolumn{3}{c}{Sleep staging (1 s)} & \multicolumn{3}{c}{Arousal detection (1 s)} \\
\cmidrule(lr){2-4} \cmidrule(l){5-7}
Input channels & F1 & $\kappa$ & Bal.\ Acc. & F1 & Event F1 & AUPRC \\
\midrule
All channels & 0.790{\scriptsize$\pm$0.001} & 0.762{\scriptsize$\pm$0.001} & 0.798{\scriptsize$\pm$0.003} & 0.563{\scriptsize$\pm$0.008} & 0.431{\scriptsize$\pm$0.013} & 0.390{\scriptsize$\pm$0.001} \\
F3, F4, C3, C4, O1, O2, E1, E2, chin & 0.785{\scriptsize$\pm$0.001} & 0.755{\scriptsize$\pm$0.001} & 0.794{\scriptsize$\pm$0.003} & 0.546{\scriptsize$\pm$0.007} & 0.404{\scriptsize$\pm$0.012} & 0.369{\scriptsize$\pm$0.001} \\
C3, C4, E1, E2, chin & 0.782{\scriptsize$\pm$0.001} & 0.751{\scriptsize$\pm$0.001} & 0.791{\scriptsize$\pm$0.003} & 0.545{\scriptsize$\pm$0.007} & 0.397{\scriptsize$\pm$0.012} & 0.366{\scriptsize$\pm$0.001} \\
C3, E1, chin & 0.776{\scriptsize$\pm$0.001} & 0.743{\scriptsize$\pm$0.001} & 0.785{\scriptsize$\pm$0.003} & 0.544{\scriptsize$\pm$0.006} & 0.384{\scriptsize$\pm$0.011} & 0.358{\scriptsize$\pm$0.001} \\
C3, E1 & 0.768{\scriptsize$\pm$0.002} & 0.735{\scriptsize$\pm$0.001} & 0.774{\scriptsize$\pm$0.003} & 0.531{\scriptsize$\pm$0.006} & 0.377{\scriptsize$\pm$0.010} & 0.316{\scriptsize$\pm$0.001} \\
C3, chin & 0.766{\scriptsize$\pm$0.001} & 0.733{\scriptsize$\pm$0.002} & 0.773{\scriptsize$\pm$0.004} & 0.542{\scriptsize$\pm$0.007} & 0.368{\scriptsize$\pm$0.011} & 0.344{\scriptsize$\pm$0.001} \\
F3, F4, C3, C4, O1, O2 & 0.772{\scriptsize$\pm$0.001} & 0.740{\scriptsize$\pm$0.002} & 0.777{\scriptsize$\pm$0.003} & 0.539{\scriptsize$\pm$0.006} & 0.394{\scriptsize$\pm$0.010} & 0.323{\scriptsize$\pm$0.002} \\
F3, F4 & 0.765{\scriptsize$\pm$0.001} & 0.731{\scriptsize$\pm$0.002} & 0.770{\scriptsize$\pm$0.003} & 0.535{\scriptsize$\pm$0.008} & 0.378{\scriptsize$\pm$0.012} & 0.312{\scriptsize$\pm$0.001} \\
C3 & 0.757{\scriptsize$\pm$0.002} & 0.722{\scriptsize$\pm$0.002} & 0.762{\scriptsize$\pm$0.003} & 0.534{\scriptsize$\pm$0.007} & 0.365{\scriptsize$\pm$0.011} & 0.301{\scriptsize$\pm$0.001} \\
C4 & 0.755{\scriptsize$\pm$0.001} & 0.719{\scriptsize$\pm$0.002} & 0.760{\scriptsize$\pm$0.003} & 0.533{\scriptsize$\pm$0.007} & 0.362{\scriptsize$\pm$0.011} & 0.302{\scriptsize$\pm$0.001} \\
F3 & 0.757{\scriptsize$\pm$0.001} & 0.722{\scriptsize$\pm$0.001} & 0.762{\scriptsize$\pm$0.003} & 0.532{\scriptsize$\pm$0.008} & 0.364{\scriptsize$\pm$0.012} & 0.297{\scriptsize$\pm$0.001} \\
F4 & 0.754{\scriptsize$\pm$0.002} & 0.718{\scriptsize$\pm$0.001} & 0.760{\scriptsize$\pm$0.003} & 0.532{\scriptsize$\pm$0.007} & 0.360{\scriptsize$\pm$0.012} & 0.300{\scriptsize$\pm$0.001} \\
\bottomrule
\end{tabular}
\end{table*}

\subsubsection{Sleep staging and arousal detection with all channels}
With all channels of a night, TNT reaches a sleep-staging macro-F1 of 0.790, Cohen's $\kappa$ of 0.762, and balanced accuracy of 0.798 at 1-s resolution (Table~\ref{tab:configs}). Aggregated to 30-s epochs, macro-F1 is 0.796, $\kappa$ 0.769, and balanced accuracy 0.804 (Table~\ref{tab:main}). In the representative 30-second segment shown in Fig.~\ref{fig:tnt_sleep_arousal}, TNT assigns N2 to every second, in agreement with the expert, and its arousal probability exceeds the threshold in the middle of the window, and the detected arousal closely matches the expert onset and offset. The confusion matrix in Fig.~\ref{fig:tnt_sleep_arousal}b shows strong discrimination for REM, Wake, N2, and N3, with most residual errors concentrated in N1, which is more frequently confused with neighboring transitional stages. For arousal detection, TNT reaches a sample-level macro-F1 of 0.563, an event F1 of 0.431, and an AUPRC of 0.390. Fig.~\ref{fig:tnt_sleep_arousal}c shows that 87\% of arousal seconds are detected, at the cost of false positives on 15\% of no-event seconds; because arousal seconds make up only about 2\% of the data, these false positives limit precision at the default threshold of 0.5. Supplementary Fig.~S1 complements these results with a whole-night example from one representative subject. Across the full recording, TNT closely follows the expert hypnogram, capturing both prolonged stable sleep periods and stage transitions, while the arousal probability remains responsive to transient events that align with expert arousal annotation.

\subsubsection{Robustness to varying channel availability}
A key requirement for practical sleep monitoring is robustness to varying sensor availability. To evaluate this, we evaluated the same trained model under progressively reduced channel configurations at test time. TNT degrades gracefully as channels are removed. Table~\ref{tab:main} and Table~\ref{tab:configs} compare the models across channel configurations ranging from a single EEG derivation to the full montage. At 1-s resolution, its macro-F1 decreases from 0.790 with all channels to 0.782 with five channels, 0.772 with the six EEG derivations, and 0.757 with C3-M2 alone. Across all 12 configurations, it ranges from 0.754 to 0.790, and $\kappa$ from 0.718 to 0.762. EOG and chin EMG contribute more than additional EEG derivations: the five-channel montage with two EEG derivations outperforms the six-EEG montage. Arousal detection depends more on the montage, with AUPRC decreasing from 0.390 to 0.301 and event F1 from 0.431 to 0.365 with C3-M2 alone, yet its event F1 remains the highest of all models in each evaluated configuration. The seed-to-seed standard deviation of every sleep-staging and arousal metric is at most 0.013 in every configuration, indicating that training is stable across seeds for every channel configuration.

On C3-M2 alone, the input of the single-EEG sleep-staging models, TNT reaches a 30-s macro-F1 of 0.763, $\kappa$ of 0.729, and balanced accuracy of 0.768, ahead of the strongest of them, DeepSleepNet (0.754, 0.728, and 0.751), and of SleepTransformer and AttnSleep (Table~\ref{tab:main}). U-Sleep and SeqSleepNet, which were trained with EOG or with EOG and chin EMG, lose accuracy when these inputs are missing. On their own montages they reach 0.764 and 0.766, still below TNT on the same montages with 0.774 and 0.782 (Supplementary Table~S3). The same ranking holds with C4-M1, F3-M2, or F4-M1 as the single-EEG input (Supplementary Table~S3).

The EEG foundation models were fully fine-tuned on the six EEG derivations. With these inputs, LaBraM is the strongest of them and close to TNT in sleep staging, with macro-F1 0.767 vs.\ 0.777 and $\kappa$ 0.749 vs.\ 0.747, and it reaches a higher arousal AUPRC and sample-level macro-F1, while TNT has the higher event F1. As soon as derivations are removed, however, the foundation models fail. With C3-M2 alone their sleep-staging macro-F1 falls to 0.377 for LaBraM, 0.504 for CBraMod, and 0.585 for BIOT, and with F3-M2 and F4-M1 to 0.512--0.523, whereas TNT retains 0.763 (C3-M2) and 0.770 (F3-M2 and F4-M1). Their arousal AUPRC decreases to 0.147--0.271 on C3-M2, compared with 0.301 for TNT, and the event F1 of LaBraM drops to 0.047. CBraMod and BIOT obtain a higher sample-level arousal macro-F1 than TNT on single EEG derivations. This metric is computed at a fixed threshold of 0.5 and is dominated by the no-event class; these models predict far fewer arousal seconds, whereas TNT, trained with class-weighted focal loss, over-predicts at this threshold. The threshold-free AUPRC and the event F1, which better reflect clinical arousal scoring, favor TNT.

Overall, these results support the central design goal of TNT as a channel-agnostic framework for multimodal sleep analysis. Rather than depending on a fixed clinical montage, TNT maintains strong performance from the all-channel setting down to a single EEG derivation, the type of reduced montage used by many home and wearable devices.

\section{Discussion}
\label{sec:discussion}
We present TNT, a channel-agnostic, multimodal, multitask model that scores sleep stages and arousals every second from raw PSG.
Trained and tested on 72,482 nights from five clinical cohorts of the Human Sleep Project, a single TNT model reached a sleep-staging macro-F1 of 0.790 and an arousal event F1 of 0.431 with all available channels and retained a macro-F1 of 0.757 and an event F1 of 0.365 with a single central EEG derivation. Compared with five sleep-staging models trained on fixed montages and three fully fine-tuned EEG foundation models on the same nights, it achieved the highest sleep-staging macro-F1 and arousal event F1 in every configuration in which they were evaluated.

We attribute this robustness to three design choices. First, channels are described by their electrode positions and modality rather than by an input slot, and every training window is presented with a random subset of its channels, so the model never depends on a particular channel. In contrast, the EEG foundation models identify channels by name, slot, or order and were fine-tuned on one montage, and their performance collapsed as soon as derivations were removed. Second, the mask-aware channel-level transformer explicitly models how EEG, EOG, and chin EMG complement one another. In clinical scoring, distinguishing wake from REM relies on EMG muscle tone, while separating N1 from N2 depends on the interplay between EEG activity and EOG slow eye movements. By learning cross-modal attention weights over the available channels, the channel-level encoder can integrate these complementary cues in a manner analogous to human scorers; consistent with this, adding EOG and chin EMG to two EEG derivations improved staging more than adding four further EEG derivations (Table~\ref{tab:configs}). Third, joint multitask prediction from a shared representation lets both heads draw on the same physiological evidence, for example the EEG frequency shift and EMG increase that mark an arousal and also signal a stage transition, and it avoids the error propagation inherent in sequential pipelines such as CAISR~\cite{nasiri2025caisr}.
Moreover, because TNT outputs both labels every second, its per-second hypnodensity additionally exposes within-epoch transitions and stage uncertainty, such as the ambiguity between wake and N1 around sleep onset, that a 30-s hypnogram hides, while its output aggregated to 30-s epochs is at least as accurate as that of models trained at the epoch level.

In channel-ablation experiments, baseline EEG foundation models showed substantial and uneven degradation as channels were removed, whereas TNT degraded much more gracefully. This has direct practical relevance: in home monitoring, wearable systems, and longitudinal studies the available channels often differ across devices, and a model that remains reliable under such variation can be deployed broadly without device-specific retraining.

Several limitations should be acknowledged. First, the current system addresses only sleep staging and arousal detection. Extending it to apnea and limb movement detection is needed before claiming a fully unified PSG scoring system and would enable a more complete comparison with CAISR~\cite{nasiri2025caisr}.
Second, reduced montages were simulated by removing channels from clinical PSG; signals from wearable devices differ in electrode placement, contact quality, and noise, and TNT has not yet been evaluated on wearable recordings. Third, all cohorts come from the Human Sleep Project; although training, validation, and test sets are subject-disjoint, performance on recordings from other sites, scorers, and acquisition systems remains to be established. Fourth, sleep-stage labels are scored at 30-s resolution, so the per-second staging is trained and evaluated against epoch labels, and its ability to localize within-epoch transitions has been shown only qualitatively. The EEG foundation models were fine-tuned on a fixed six-EEG montage without channel dropping, as in their original protocols; fine-tuning them with the same random channel dropping as TNT would likely narrow the gap on sparse montages. Finally, the HSP cohorts include a pediatric cohort scored with criteria that differ partly from adult rules, and performance in specific age groups and disorders should be examined. Future work will extend TNT to respiratory and limb-movement events by adding respiratory and leg EMG channels, enabling a complete automated PSG report, and will evaluate it on external and wearable recordings, including electrode placements not seen in training.

\section{Conclusion}
\label{sec:conclusion}
TNT is a channel-agnostic, multimodal, multitask model that scores sleep stages and arousals every second from raw PSG with any set of channels. By identifying each channel by its electrode positions and modality, fusing EEG, EOG, and chin EMG within a three-level hierarchical architecture, and predicting both tasks from a shared representation, it outperformed fixed-montage sleep-staging models and fine-tuned EEG foundation models on matched inputs and maintained its performance under substantial channel reduction. We anticipate that this framework will serve as a basis for automated sleep analysis that can be deployed across clinical and reduced sensor settings without montage-specific retraining.
\section*{Data and Code Availability}
The Human Sleep Project~\cite{li2026humansleep} is available through the Brain Data Science Platform (\url{https://bdsp.io/content/hsp/3.0/}) under its data use agreement. No new data were collected for this study. Code for training and evaluating TNT, together with the subject-level splits and trained weights, will be made publicly available upon publication.

\bibliographystyle{IEEEtran}
\bibliography{refs}

\clearpage
\section*{Supplementary Material}
\setcounter{section}{0}
\setcounter{table}{0}
\setcounter{figure}{0}
\setcounter{equation}{0}
\renewcommand{\theHsection}{S\arabic{section}}
\renewcommand{\theHequation}{S\arabic{equation}}

\renewcommand{\thesection}{S\arabic{section}}
\renewcommand{\thetable}{S\arabic{table}}
\renewcommand{\thefigure}{S\arabic{figure}}
\renewcommand{\theHtable}{S\arabic{table}}
\renewcommand{\theHfigure}{S\arabic{figure}}
\renewcommand{\theequation}{S\arabic{equation}}

This document accompanies the main paper. Section, table, and figure numbers prefixed with ``S'' refer to this supplement; all others refer to the main paper.

\section{Data}
\label{app:data}

\subsubsection{Cohorts and splits}
The five HSP cohorts (S0001, I0002, I0003, I0004, and I0006) are clinical sleep-laboratory cohorts comprising diagnostic, positive airway pressure titration, and split-night studies. I0003 is a pediatric cohort, while the other four are predominantly adult (Table~\ref{tab:demographics}). All recordings were scored by sleep technicians according to the AASM criteria in effect at the time of each study into five sleep stages (W, N1, N2, N3, REM) at 30-second resolution, with arousal events annotated by start and end times. We followed a predefined subject-level partition of these cohorts into five folds, using three folds for training, one for validation, and one for testing, so that no subject contributes recordings to more than one split. A night was included if it contained EEG together with at least four other PSG signal groups, such as EOG, chin EMG, ECG, respiratory effort, airflow, or nasal pressure, an expert sleep-stage annotation, at least one annotated arousal, and at least four minutes of scored recording. Of the 88,358 nights in the five folds, 72,482 nights from 59,071 subjects met these criteria, in total 533,000 hours of scored recording.

\subsubsection{Channels and labels}
Every night contributes all of the EEG, EOG, and chin EMG channels it contains, between 3 and 24 channels per night. Each EEG electrode is included once, retaining its stored derivation when provided by the recording and otherwise referenced to the contralateral mastoid; EOG is recorded as E1-M2 and E2-M1, and chin EMG as the bipolar chin derivation. Every second of a recording receives the sleep stage of the 30-second epoch that contains it and is labeled as arousal when annotated events cover more than half of it. Unscored seconds are excluded from the losses and the metrics.

\subsubsection{Preprocessing}
Preprocessing follows prior work~\cite{perslev2021usleep, nasiri2025caisr, ganglberger2024refining}. All signals are converted to $\mu$V and resampled to 200\,Hz, filtered with zero-phase fourth-order Butterworth band-pass filters (EEG 0.5--70\,Hz, EOG 0.3--35\,Hz, chin EMG 10--70\,Hz) and 50/60\,Hz notch filters, and clipped to suppress high-amplitude artifacts (EEG at $\pm$500\,$\mu$V, EOG and EMG at the 1st and 99th percentiles of each window). The signals are then downsampled to 100\,Hz and z-scored with fixed statistics estimated once on the training set. During training, 4-min windows are drawn at random positions within the recordings. At inference, each recording is divided into consecutive non-overlapping 4-min windows, and their per-second predictions are concatenated over the whole night.

\begin{table*}[!t]
\centering
\caption{Characteristics of the five HSP cohorts used in this study (nights included after the selection criteria below).}
\label{tab:demographics}
\begin{tabular}{lcccccc}
\toprule
 & \textbf{S0001} & \textbf{I0002} & \textbf{I0003} & \textbf{I0004} & \textbf{I0006} & \textbf{All} \\
\midrule
Training nights & 12,871 & 8,503 & 8,392 & 4,101 & 9,573 & 43,440 \\
Validation nights & 4,324 & 2,829 & 2,795 & 1,367 & 3,183 & 14,498 \\
Test nights & 4,258 & 2,851 & 2,808 & 1,430 & 3,197 & 14,544 \\
N subjects & 16,589 & 12,119 & 11,584 & 5,864 & 12,915 & 59,071 \\
Scored hours ($\times10^3$) & 155 & 104 & 112 & 51 & 111 & 533 \\
Channels per night, median (range) & 9 (3--24) & 9 (5--13) & 23 (12--24) & 12 (5--23) & 9 (6--24) & 9 (3--24) \\
Age, mean (SD) & 54 (16) & 57 (17) & 8 (6) & 47 (20) & 55 (15) & 45 (24) \\
Age, 2.5th--97.5th percentile & (19, 81) & (24, 84) & (0, 20) & (7, 81) & (24, 82) & (1, 81) \\
Sex (\% female) & 42 & 45 & 42 & 42 & 51 & 44 \\
\midrule
Study type (\%) & & & & & & \\
\quad Diagnostic & 56 & 50 & 86 & 51 & 47 & 58 \\
\quad PAP titration & 23 & 27 & 13 & 42 & 36 & 26 \\
\quad Split night & 19 & 24 & 1 & 6 & 17 & 15 \\
\midrule
Race (\%) & & & & & & \\
\quad White & 78 & 64 & 49 & 63 & 48 & 62 \\
\quad Black or African American & 6 & 11 & 7 & 3 & 44 & 15 \\
\quad Asian & 3 & 4 & 2 & 12 & 2 & 4 \\
\quad Other & 9 & 13 & 23 & 12 & 1 & 11 \\
\quad Unavailable & 4 & 8 & 18 & 10 & 6 & 8 \\
\bottomrule
\end{tabular}
\end{table*}

\section{Implementation Details}
\label{app:hyperparameters}
Each input frame spans 1 second and each sequence comprises $E=240$ consecutive frames, in total 4 minutes of recording. Each training window is drawn at a random position within the scored span of a randomly chosen training night, together with all of that night's EEG, EOG, and chin EMG channels. Every training window is presented with a random subset of the channels of its recording: the number of retained channels $C'\in\{1,\dots,C\}$ is drawn with probability proportional to $1/C'$, and one EEG channel is always retained; the remaining retained channels are selected uniformly at random. Removed channels are handled exactly like channels missing from the recording ($m_c=0$).

TNT uses an embedding dimension of $D=128$. The sequence-level encoder consists of four transformer blocks with 8 attention heads and a feed-forward dimension of 1024, the channel-level encoder of one block with 8 heads and a feed-forward dimension of 128, and the shared MLP of the classification heads has two hidden layers of width 1024; dropout is set to 0.1 throughout. We train with a batch size of 16 windows for 400,000 steps using AdamW~\cite{loshchilov2019decoupled} with a peak learning rate of $1\times10^{-4}$, weight decay of $1\times10^{-4}$, a linear warm-up over 2,000 steps, and cosine decay to 5\% of the peak learning rate. All parameters are regularized by the decoupled weight decay of AdamW. Both tasks are weighted equally ($\lambda_s=\lambda_a=1$) with focusing parameter $\gamma=2$, and the class weights are the inverse class frequencies of the training set. The statistics used to standardize the log band energies of the Gabor filterbank tokenizer are computed per modality and filter from 300 randomly drawn training windows before training starts, and the filter parameters are clamped to valid ranges during training. Every 5,000 steps, the model is evaluated on validation under three channel configurations (all channels, C3-M2 with E1-M2, and C3-M2 alone), and the checkpoint with the highest mean, over these configurations, of the average of sleep-staging macro-F1 and arousal AUPRC is retained. We train five models with different random seeds (7, 17, 29, 37, and 41) that share the same validation windows. Each run was performed on a single NVIDIA RTX 6000 Ada GPU.
 Table~\ref{tab:tnt_hyperparams} summarizes the hyperparameters.

\begin{table}[t]
\centering
\caption{Hyperparameters of TNT.}
\label{tab:tnt_hyperparams}
\begin{tabular}{ll}
\hline
Hyperparameter & Value \\
\hline
Sampling rate & 100\,Hz \\
Frame resolution & 1\,s \\
Sequence length & 240 frames (4\,min) \\
Channels per training window & 1--24, $P(C')\propto 1/C'$ \\
Gabor filters $M$ & 64 \\
Initial center frequencies $f_k$ & 0.3--45\,Hz, log-spaced \\
Initial $Q_k$ & 6 \\
Initial pooling width $\tau_k$ & 0.5\,s \\
Fourier features per electrode & 32 ($\mathcal{N}(0,0.5^2)$) \\
Electrode position noise (SD) & 5\,mm \\
Embedding dimension $D$ & 128 \\
Sequence-level blocks & 4 (8 heads, FFN 1024) \\
Channel-level blocks & 1 (8 heads, FFN 128) \\
Classification MLP & 2 layers of 1024 \\
Dropout & 0.1 \\
Parameters & 2.70\,M \\
Batch size & 16 windows \\
Optimizer & AdamW \\
Peak learning rate & $1\times10^{-4}$ \\
Weight decay & $1\times10^{-4}$ \\
Warm-up & 2,000 steps \\
Schedule & cosine to 5\% of peak \\
Training steps & 400,000 \\
Validation interval & 5,000 steps \\
Focal-loss $\gamma$ & 2.0 \\
Task weights $\lambda_s,\lambda_a$ & 1, 1 \\
Precision & bfloat16 \\
\hline
\end{tabular}
\end{table}

\section{Baselines}
\label{app:baselines}
All baselines use the same training nights and signal filtering as TNT, select their checkpoints on the same validation nights, are tested on the same test nights, and are trained with the same five random seeds.

\emph{Sleep-staging models.} DeepSleepNet~\cite{supratak2017deepsleepnet}, SleepTransformer~\cite{phan2022sleeptransformer}, AttnSleep~\cite{eldele2021attnsleep}, U-Sleep~\cite{perslev2021usleep}, and SeqSleepNet~\cite{phan2019seqsleepnet} are each trained at 30-second resolution on the input montage of their original publication: C3-M2 for DeepSleepNet, SleepTransformer, and AttnSleep; C3-M2 and E1-M2 for U-Sleep; and C3-M2, E1-M2, and chin EMG for SeqSleepNet. We follow the training procedures of the official implementations, with checkpoint selection on validation macro-F1. At test time, an input channel that is absent from a configuration is set to zero, and the single-EEG models receive C4-M1, F3-M2, or F4-M1 in place of C3-M2 in the corresponding configurations.

\emph{EEG foundation models.} LaBraM~\cite{jianglarge}, CBraMod~\cite{wangcbramod}, and BIOT~\cite{yang2023biot} are initialized from their public pretrained weights and fully fine-tuned end to end, separately for sleep staging and arousal detection, on the six EEG derivations F3-M2, F4-M1, C3-M2, C4-M1, O1-M2, and O2-M1 at 200\,Hz with the amplitude scaling of each model. To give them the same 4-minute context as TNT, each model encodes the window in 30-second chunks (10-second chunks for LaBraM, within its pretraining length), its token embeddings are averaged over channels, and a one-layer transformer over the 8 epochs (sleep staging) or the 240 seconds (arousal detection) of the window produces the predictions. We use the optimizer settings of the official fine-tuning code, with checkpoint selection on validation macro-F1 or AUPRC. At test time, channels absent from a configuration are removed from the input.

\section{Evaluation Details}
\label{app:evaluation}
All metrics are computed on whole test nights by pooling the scored seconds, or epochs, of all nights. Macro-F1 and balanced accuracy summarize sleep-staging performance while accounting for class imbalance, and Cohen's $\kappa$ measures agreement beyond chance. For arousal detection, the sample-level macro-F1 is computed over all scored seconds at a threshold of 0.5 on the per-second arousal probability, the event-level F1 is computed by forming predicted events from runs of positive seconds, merging runs separated by gaps of at most 1\,s and splitting events longer than 30\,s, and matching them to annotated events by any overlap; and the AUPRC is threshold-free and informative given the low prevalence of arousal seconds.

\emph{Channel configurations.} Each test night is evaluated with all of its channels and with reduced configurations obtained by removing channels at inference: the nine canonical channels (F3-M2, F4-M1, C3-M2, C4-M1, O1-M2, O2-M1, E1-M2, E2-M1, and chin EMG); C3-M2, C4-M1, E1-M2, E2-M1, and chin EMG; C3-M2 with E1-M2 and chin EMG; C3-M2 with E1-M2; C3-M2 with chin EMG; the six EEG derivations; F3-M2 with F4-M1; and the single derivations C3-M2, C4-M1, F3-M2, and F4-M1. All results are reported on the paired set of test nights that contain every channel of all 12 configurations.

\emph{Matched-resolution comparison.} Because the sleep-staging baselines and the foundation models predict one stage per 30-second epoch, sleep-staging comparisons with them are scored on each night's AASM epoch grid: the per-second stage probabilities of TNT are averaged over each 30-second epoch before the most likely stage is taken, so that all models make the same number of decisions on the same epochs. Arousal detection is compared at 1-second resolution.

\section{Additional Results}
\label{app:additional_results}
\begin{figure*}[!t]
    \centering
    \includegraphics[width=\textwidth]{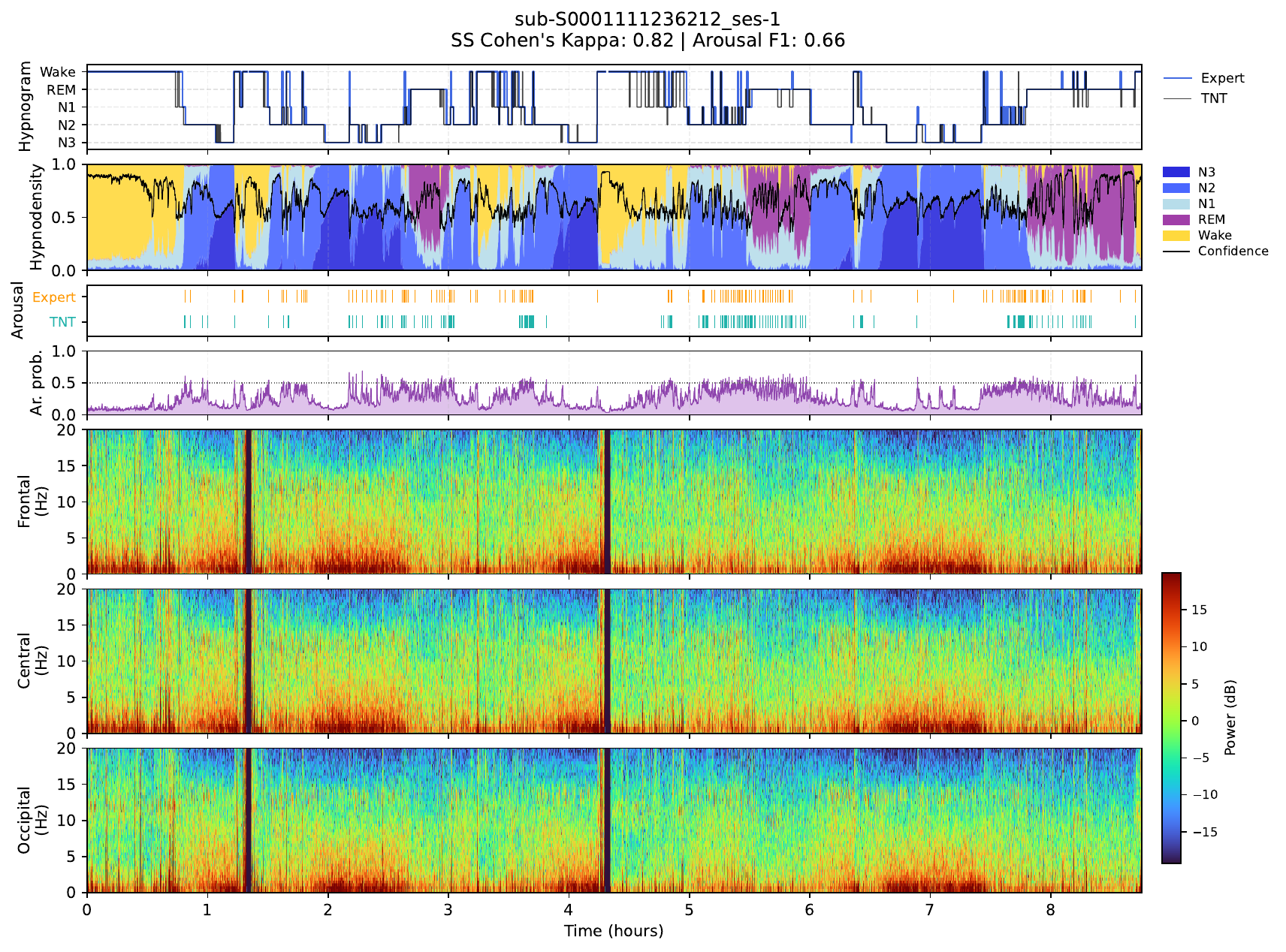}
    \caption{\textbf{Whole-night TNT predictions for one representative subject} (all channels, 8.7 hours of scored recording). From top to bottom: expert and TNT hypnograms, sleep-stage hypnodensity, arousal annotations and probability, and frontal/central/occipital EEG spectrograms. TNT closely tracks the expert hypnogram and arousal markings throughout the recording.}
    \label{fig:tnt_whole_night}
\end{figure*}

Table~\ref{tab:baselines} reports the comparison with the baselines on the channel configurations not shown in Table~I of the main paper (TNT on all 12 configurations is in Table~II of the main paper), and Fig.~\ref{fig:tnt_whole_night} shows a whole-night example.

\begin{table*}[!t]
\centering
\caption{Comparison with the baselines on the remaining channel configurations (protocol as in Table~I of the main paper). The single-EEG models DeepSleepNet, SleepTransformer, and AttnSleep receive the configuration's channel in place of C3-M2.}
\label{tab:baselines}
\setlength{\tabcolsep}{4pt}
\begin{tabular}{llcccccc}
\toprule
& & \multicolumn{3}{c}{Sleep staging (30 s)} & \multicolumn{3}{c}{Arousal detection (1 s)} \\
\cmidrule(lr){3-5} \cmidrule(l){6-8}
Channels & Model & F1 & $\kappa$ & Bal.\ Acc. & F1 & Event F1 & AUPRC \\
\midrule
C3, E1, chin & SeqSleepNet & 0.766{\scriptsize$\pm$0.004} & 0.745{\scriptsize$\pm$0.002} & 0.764{\scriptsize$\pm$0.006} & -- & -- & -- \\
 & \textbf{TNT (ours)} & \textbf{0.782}{\scriptsize$\pm$0.001} & \textbf{0.750}{\scriptsize$\pm$0.001} & \textbf{0.790}{\scriptsize$\pm$0.003} & 0.544{\scriptsize$\pm$0.006} & 0.384{\scriptsize$\pm$0.011} & 0.358{\scriptsize$\pm$0.001} \\
\midrule
C3, E1 & U-Sleep & 0.764{\scriptsize$\pm$0.005} & 0.739{\scriptsize$\pm$0.006} & 0.755{\scriptsize$\pm$0.005} & -- & -- & -- \\
 & SeqSleepNet$^{\mathrm{a}}$ & 0.743{\scriptsize$\pm$0.006} & 0.718{\scriptsize$\pm$0.006} & 0.734{\scriptsize$\pm$0.009} & -- & -- & -- \\
 & \textbf{TNT (ours)} & \textbf{0.774}{\scriptsize$\pm$0.002} & \textbf{0.742}{\scriptsize$\pm$0.001} & \textbf{0.780}{\scriptsize$\pm$0.003} & 0.531{\scriptsize$\pm$0.006} & 0.377{\scriptsize$\pm$0.010} & 0.316{\scriptsize$\pm$0.001} \\
\midrule
F3, F4 & LaBraM & 0.512{\scriptsize$\pm$0.086} & 0.489{\scriptsize$\pm$0.081} & 0.510{\scriptsize$\pm$0.066} & 0.535{\scriptsize$\pm$0.024} & 0.156{\scriptsize$\pm$0.075} & 0.199{\scriptsize$\pm$0.024} \\
 & CBraMod & 0.523{\scriptsize$\pm$0.026} & 0.488{\scriptsize$\pm$0.021} & 0.536{\scriptsize$\pm$0.019} & \textbf{0.609}{\scriptsize$\pm$0.022} & 0.307{\scriptsize$\pm$0.045} & 0.290{\scriptsize$\pm$0.020} \\
 & BIOT & 0.521{\scriptsize$\pm$0.054} & 0.470{\scriptsize$\pm$0.050} & 0.546{\scriptsize$\pm$0.041} & 0.596{\scriptsize$\pm$0.015} & 0.267{\scriptsize$\pm$0.037} & 0.286{\scriptsize$\pm$0.014} \\
 & \textbf{TNT (ours)} & \textbf{0.770}{\scriptsize$\pm$0.001} & \textbf{0.738}{\scriptsize$\pm$0.002} & \textbf{0.775}{\scriptsize$\pm$0.003} & 0.535{\scriptsize$\pm$0.008} & \textbf{0.378}{\scriptsize$\pm$0.012} & \textbf{0.312}{\scriptsize$\pm$0.001} \\
\midrule
C4 & DeepSleepNet & 0.747{\scriptsize$\pm$0.007} & 0.719{\scriptsize$\pm$0.010} & 0.744{\scriptsize$\pm$0.008} & -- & -- & -- \\
 & SleepTransformer & 0.734{\scriptsize$\pm$0.002} & 0.711{\scriptsize$\pm$0.001} & 0.729{\scriptsize$\pm$0.006} & -- & -- & -- \\
 & AttnSleep & 0.672{\scriptsize$\pm$0.003} & 0.624{\scriptsize$\pm$0.005} & 0.673{\scriptsize$\pm$0.002} & -- & -- & -- \\
 & U-Sleep$^{\mathrm{a}}$ & 0.731{\scriptsize$\pm$0.012} & 0.699{\scriptsize$\pm$0.016} & 0.726{\scriptsize$\pm$0.008} & -- & -- & -- \\
 & SeqSleepNet$^{\mathrm{a}}$ & 0.539{\scriptsize$\pm$0.013} & 0.485{\scriptsize$\pm$0.020} & 0.528{\scriptsize$\pm$0.020} & -- & -- & -- \\
 & LaBraM & 0.351{\scriptsize$\pm$0.074} & 0.309{\scriptsize$\pm$0.090} & 0.393{\scriptsize$\pm$0.055} & 0.505{\scriptsize$\pm$0.018} & 0.043{\scriptsize$\pm$0.068} & 0.155{\scriptsize$\pm$0.026} \\
 & CBraMod & 0.503{\scriptsize$\pm$0.021} & 0.468{\scriptsize$\pm$0.019} & 0.516{\scriptsize$\pm$0.020} & \textbf{0.604}{\scriptsize$\pm$0.021} & 0.306{\scriptsize$\pm$0.044} & 0.260{\scriptsize$\pm$0.021} \\
 & BIOT & 0.596{\scriptsize$\pm$0.043} & 0.537{\scriptsize$\pm$0.042} & 0.589{\scriptsize$\pm$0.036} & 0.594{\scriptsize$\pm$0.016} & 0.275{\scriptsize$\pm$0.038} & 0.271{\scriptsize$\pm$0.011} \\
 & \textbf{TNT (ours)} & \textbf{0.760}{\scriptsize$\pm$0.001} & \textbf{0.726}{\scriptsize$\pm$0.002} & \textbf{0.766}{\scriptsize$\pm$0.003} & 0.533{\scriptsize$\pm$0.007} & \textbf{0.362}{\scriptsize$\pm$0.011} & \textbf{0.302}{\scriptsize$\pm$0.001} \\
\midrule
F3 & DeepSleepNet & 0.744{\scriptsize$\pm$0.006} & 0.718{\scriptsize$\pm$0.008} & 0.741{\scriptsize$\pm$0.007} & -- & -- & -- \\
 & SleepTransformer & 0.724{\scriptsize$\pm$0.004} & 0.703{\scriptsize$\pm$0.006} & 0.724{\scriptsize$\pm$0.005} & -- & -- & -- \\
 & AttnSleep & 0.676{\scriptsize$\pm$0.004} & 0.634{\scriptsize$\pm$0.006} & 0.680{\scriptsize$\pm$0.002} & -- & -- & -- \\
 & U-Sleep$^{\mathrm{a}}$ & 0.733{\scriptsize$\pm$0.008} & 0.706{\scriptsize$\pm$0.012} & 0.729{\scriptsize$\pm$0.005} & -- & -- & -- \\
 & SeqSleepNet$^{\mathrm{a}}$ & 0.528{\scriptsize$\pm$0.012} & 0.458{\scriptsize$\pm$0.020} & 0.515{\scriptsize$\pm$0.020} & -- & -- & -- \\
 & LaBraM & 0.378{\scriptsize$\pm$0.080} & 0.353{\scriptsize$\pm$0.091} & 0.410{\scriptsize$\pm$0.057} & 0.517{\scriptsize$\pm$0.022} & 0.093{\scriptsize$\pm$0.080} & 0.149{\scriptsize$\pm$0.027} \\
 & CBraMod & 0.489{\scriptsize$\pm$0.018} & 0.453{\scriptsize$\pm$0.022} & 0.509{\scriptsize$\pm$0.018} & \textbf{0.612}{\scriptsize$\pm$0.022} & 0.323{\scriptsize$\pm$0.044} & 0.255{\scriptsize$\pm$0.023} \\
 & BIOT & 0.513{\scriptsize$\pm$0.041} & 0.456{\scriptsize$\pm$0.043} & 0.540{\scriptsize$\pm$0.032} & 0.593{\scriptsize$\pm$0.025} & 0.266{\scriptsize$\pm$0.058} & 0.269{\scriptsize$\pm$0.014} \\
 & \textbf{TNT (ours)} & \textbf{0.763}{\scriptsize$\pm$0.001} & \textbf{0.729}{\scriptsize$\pm$0.001} & \textbf{0.768}{\scriptsize$\pm$0.003} & 0.532{\scriptsize$\pm$0.008} & \textbf{0.364}{\scriptsize$\pm$0.012} & \textbf{0.297}{\scriptsize$\pm$0.001} \\
\midrule
F4 & DeepSleepNet & 0.741{\scriptsize$\pm$0.006} & 0.713{\scriptsize$\pm$0.009} & 0.738{\scriptsize$\pm$0.007} & -- & -- & -- \\
 & SleepTransformer & 0.722{\scriptsize$\pm$0.004} & 0.700{\scriptsize$\pm$0.006} & 0.720{\scriptsize$\pm$0.005} & -- & -- & -- \\
 & AttnSleep & 0.670{\scriptsize$\pm$0.004} & 0.625{\scriptsize$\pm$0.006} & 0.674{\scriptsize$\pm$0.002} & -- & -- & -- \\
 & U-Sleep$^{\mathrm{a}}$ & 0.728{\scriptsize$\pm$0.010} & 0.699{\scriptsize$\pm$0.014} & 0.725{\scriptsize$\pm$0.006} & -- & -- & -- \\
 & SeqSleepNet$^{\mathrm{a}}$ & 0.521{\scriptsize$\pm$0.013} & 0.451{\scriptsize$\pm$0.021} & 0.509{\scriptsize$\pm$0.021} & -- & -- & -- \\
 & LaBraM & 0.389{\scriptsize$\pm$0.090} & 0.357{\scriptsize$\pm$0.104} & 0.418{\scriptsize$\pm$0.065} & 0.515{\scriptsize$\pm$0.023} & 0.085{\scriptsize$\pm$0.083} & 0.153{\scriptsize$\pm$0.022} \\
 & CBraMod & 0.487{\scriptsize$\pm$0.021} & 0.446{\scriptsize$\pm$0.023} & 0.503{\scriptsize$\pm$0.020} & \textbf{0.607}{\scriptsize$\pm$0.022} & 0.310{\scriptsize$\pm$0.043} & 0.254{\scriptsize$\pm$0.023} \\
 & BIOT & 0.510{\scriptsize$\pm$0.066} & 0.457{\scriptsize$\pm$0.061} & 0.532{\scriptsize$\pm$0.047} & 0.587{\scriptsize$\pm$0.014} & 0.256{\scriptsize$\pm$0.026} & 0.261{\scriptsize$\pm$0.021} \\
 & \textbf{TNT (ours)} & \textbf{0.759}{\scriptsize$\pm$0.002} & \textbf{0.724}{\scriptsize$\pm$0.001} & \textbf{0.765}{\scriptsize$\pm$0.003} & 0.532{\scriptsize$\pm$0.007} & \textbf{0.360}{\scriptsize$\pm$0.012} & \textbf{0.300}{\scriptsize$\pm$0.001} \\
\bottomrule
\end{tabular}
\\[2pt]\footnotesize{$^{\mathrm{a}}$Inputs that the model was trained with but that are absent from the configuration are set to zero.}
\end{table*}

\end{document}